\documentclass{article}
\usepackage[T1]{fontenc}
\usepackage{microtype}
\usepackage{graphicx}
\usepackage{placeins}
\usepackage{booktabs}
\usepackage{xcolor}
\usepackage{xurl}
\usepackage{hyperref}

\usepackage{preprint}
\usepackage{amsmath,amssymb}
\usepackage{tikz}

\newenvironment{packeditemize}{
\begin{list}{$\bullet$}{
\setlength{\itemsep}{1.5pt}
\setlength{\labelwidth}{8pt}
\setlength{\leftmargin}{10pt}
\setlength{\labelsep}{3pt}
\setlength{\listparindent}{\parindent}
\setlength{\parsep}{1.5pt}
\setlength{\parskip}{1.5pt}
\setlength{\topsep}{1.5pt}}}{\end{list}}

\preprinttitlerunning{MINT: Online Monitoring of Model Internals During Distributed LLM Training}
\begin{document}
\twocolumn[
\preprinttitle{MINT: Online Monitoring of Model Internals During Distributed LLM Training}
\begin{preprintauthorlist}
\preprintauthor{Sixian Xiong}{}\quad
\preprintauthor{Nengneng Yu}{}\quad
\preprintauthor{Yibo Zhao}{}\quad
\preprintauthor{Wei Wang}{}\quad
\preprintauthor{Zaoxing Liu}{}\par
\vspace{0.5em}
University of Maryland, College Park
\end{preprintauthorlist}
\vskip 0.3in
\begin{abstract}
Pretraining a large language model takes weeks, yet operators still judge it
by loss curves and occasional benchmarks that can miss a fault confined to a
single layer or expert. Model internals carry much richer information, but monitoring them
continuously requires moving large, sharded tensors off the GPU without
slowing down training. We present MINT, a system for online monitoring of model internals
in distributed training. Our key observation is that training is periodic. The windows in which
device-to-host copies do not interfere with training recur in every iteration,
and MINT learns online how much data each window can carry. On three MoE models with up to 32 H100 GPUs, MINT adds 0.002--1.94\% overhead per signal,
versus 7.53--71.42\% for hook-based tools. Its signals track downstream
performance better than validation loss (Pearson 0.809--0.861 vs.\ 0.670) and
catch an injected corruption and a reproduced expert-duplication bug at the
first affected iteration, while training loss changes by less than 1\%.

MINT is available at
\url{https://github.com/ProjectDMX/DMI}.
\end{abstract}

]
\section{Introduction}

Pretraining a large language model (LLM) can occupy a GPU cluster for weeks.
Throughout the run, operators need timely answers to two questions: is the
model acquiring useful capabilities, and is training behaving correctly? The
answers drive costly decisions, such as whether to continue, adjust the data
mix or learning rate, roll back to a checkpoint, or stop early.

Today, operators mainly rely on two kinds of evidence, each with clear
limitations. The
first is aggregate statistics such as training loss, gradient norm, and
periodic benchmark scores. These are general and cheap to log, but coarse.
Benchmarks require extra model execution and therefore run rarely; OLMo, for
example, evaluated once every 1,000 steps, or about four billion
tokens~\cite{groeneveld-etal-2024-olmo}. Scalar statistics compress the entire
model into a few numbers, so a fault confined to one layer, head, or expert
can leave them almost unchanged. The second is specialized monitors that
target a particular failure, such as correctness checkers built on training
invariants or tensor fingerprints~\cite{TrainCheckOSDI2025,318527,318525}.
These are precise but narrow, and each new concern calls for a new tool.

\begin{figure}[t]
  \centering
  \includegraphics[width=0.48\textwidth,trim=0 11bp 0 3bp,clip]{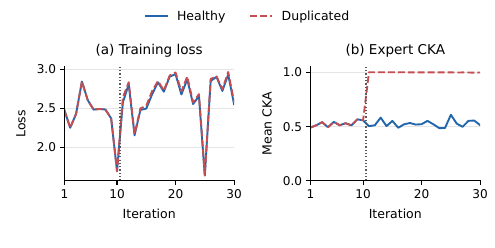}
  \vspace{-7mm}
  \caption{A checkpoint-loading bug duplicates experts after iteration 10. Training
  loss (left) barely changes, while expert-output CKA (right), a signal from
  model internals, detects the duplication immediately.
  }
  \label{fig:health-expert-cka}
   \vspace{-4mm}
\end{figure}

Recent work suggests that a richer source of evidence lies in the model's
own internals. Routing pathways and the intrinsic dimension of hidden states track
memorization, generalization, convergence, and
overfitting~\cite{li2026grokking,NEURIPS2025_61c2c633}. Query/key (Q/K) update geometry exposes a low-precision attention failure before the loss
reacts~\cite{qiu2026lowprecision,huang2026mechanismmonitors}. Similarity
between expert outputs reveals experts silently duplicated by a
checkpoint-loading bug~\cite{megatron8045,do-etal-2025-simsmoe}; as
Figure~\ref{fig:health-expert-cka} shows, the loss barely moves while the
affected experts become nearly identical. However, these signals are
typically computed with one-off instrumentation, which is expensive when done naively. In our experiments, capturing even a single signal with PyTorch
hooks or NNsight~\cite{3454287.3455008,DBLP:conf/iclr/Fiotto-KaufmanL25}
slows training substantially (Section~\ref{sec:overhead}). As the list of useful signals grows, writing
custom instrumentation for each one becomes impractical.

Ideally, operators would declare any internal signal they care about and have
it computed continuously at negligible cost to training. This is
challenging for three reasons: analyses span layers, samples, and iterations
that individual hooks do not; captured tensors must be copied device-to-host
(D2H) without colliding with bursty training communication on the shared
PCIe link; and distributed execution fragments tensors whose records arrive
asynchronously and must be reassembled without mixing samples or attempts.

In this paper, we present {\bf MINT} (\textbf{M}odel \textbf{IN}ternals in \textbf{T}raining), a system for monitoring heterogeneous
signals from model internals in distributed LLM training. The design of MINT builds on four ideas, the most important of which is the
periodicity of training:
\begin{packeditemize}
  \item \textbf{Exploiting training periodicity.} Each iteration replays
  the same schedule of computation and communication, so windows in which a
  D2H copy does not disturb training recur at predictable positions. MINT
  tracks these windows on the GPU itself, even under CUDA Graph replay, and
  learns from completion feedback how many bytes each window can absorb.
  Because a copy directly conflicts with training only on its own GPU's PCIe path, each rank does this without cross-rank coordination.
  \item \textbf{Decoupling capture from transfer.} A device-to-device copy into
  a bounded GPU ring is about 20$\times$ faster than D2H on an H100
  (1.1~TB/s vs.\ 55~GB/s). MINT therefore saves each value at training speed,
  compacts it to the regions an analysis needs, and defers the slow host
  transfer to these windows.
  \item \textbf{Declarative monitoring.} Users describe
  each analysis by the values it reads, the training event that triggers it,
  and the function it computes. \emph{HookPoints} are named locations in
  model execution, such as a layer's hidden-state input or a
  mixture-of-experts (MoE) router's logits, where MINT can capture values. MINT derives from these declarations
  which HookPoints to enable, when to run the analysis, and how to reassemble its
  inputs, so a new signal needs no new instrumentation and one captured data
  pool can feed many signals.
  \item \textbf{Context-carrying records.} Every record carries its
  sample, iteration, attempt, and shard identity from the moment of capture.
  Checking input completeness then reduces to counting records per rank, and
  reassembling distributed tensors becomes a layout-driven merge
  (concatenate shards, deduplicate replicas, sum partial results) that never
  mixes samples or attempts.
\end{packeditemize}

We implement MINT in about 39K lines of code (11.7K CUDA/C++ and 27.6K
Python, of which only 1.8K lines live inside Megatron-LM~\cite{megatron-lm})
and evaluate it on three MoE models with up to 32 H100 GPUs. MINT adds
0.002--1.94\% overhead per monitored signal, versus 7.53--71.42\% for
hook-based tools, and stays below 5\% even under full capture, where the
baselines exceed 37\%. Its copies overlap training communication for only
7.76\% of their active time, and simulation projects below 0.12\% overhead at
up to 8,192 GPUs. Its hidden-state and routing signals track downstream
performance better than validation loss (mean correlation 0.81--0.86 vs.\
0.67), and both health monitors catch their faults at the first affected
iteration while training loss changes by less than 1\%.

Our contributions are as follows:
\begin{packeditemize}
  \item We frame online training monitoring as the continuous observation of
  model-internal records that remain queryable with their training,
  execution, and distributed context
  (Sections~\ref{sec:bg-observing}--\ref{sec:challenges}).
  \item We design MINT, which combines declarative monitoring signals, bounded
  GPU capture with transfers placed in learned low-interference windows, and
  context-preserving storage and analysis
  (Sections~\ref{sec:signal-interface}--\ref{sec:storage-analysis}).
  \item We show that MINT keeps monitoring overhead low on real MoE training
  and at simulated scale (Sections~\ref{sec:overhead} and~\ref{sec:scalability}).
  \item We demonstrate three quality signals and two health applications
  built on MINT, detecting update corruption and exposing duplicated experts
  (Section~\ref{sec:monitoring-eval}).
\end{packeditemize}

\section{Background and Motivation}

\subsection{Online Training Monitoring}
\label{sec:bg-monitoring}

\begin{table*}[t]
  \centering
  \footnotesize
  \setlength{\tabcolsep}{3.8pt}
  \caption{Representative model-internal training signals, the internal data
  they read, and the values each one combines.}
  \label{tab:internal-signals}
  \begin{tabular}{@{}llll@{}}
    \toprule
    \textbf{Category} & \textbf{Signal} & \textbf{Internal data} & \textbf{Values combined} \\
    \midrule
    Learning progress   & Local intrinsic dimension~\cite{NEURIPS2025_61c2c633} & Hidden states & Nearby tokens in a layer \\
                        & Pathway edit distance~\cite{li2026grokking} & Router decisions & One sample across MoE layers \\
                        & Expert specialization~\cite{muennighoff2025olmoe} & Router assignments & Tokens by domain and vocabulary \\
    \midrule
    Numerical stability & Activation norm~\cite{zhang2022optopenpretrainedtransformer} & Final-layer activations & Consecutive training steps \\
                        & Hidden-state variance~\cite{kim2025periln} & Hidden states & All layers \\
                        & Q/K update concentration~\cite{huang2026mechanismmonitors} & Parameter updates & Consecutive training steps \\
    \midrule
    Silent faults       & Expert CKA~\cite{do-etal-2025-simsmoe} & Expert outputs & Expert pairs on the same tokens \\
    \bottomrule
  \end{tabular}
\end{table*}
\noindent\textbf{Conventional monitoring signals.} The most widely watched signal is the loss curve. Training loss, the next-token cross-entropy averaged over each step's global batch, comes directly from the forward pass and is logged at every step. Held-out loss applies the same objective to data excluded from training and is evaluated periodically. To track training quality, operators pair held-out loss with periodic downstream benchmarks such as MMLU~\cite{hendrycks2021mmlu}, BIG-Bench~\cite{srivastava2023beyond}, and HELM~\cite{liang2023holistic}, run through standardized evaluation harnesses~\cite{eval-harness}. To track training health, they monitor the training-loss curve for spikes, plateaus, and divergence, alongside scalar statistics such as gradient norm, clipping rate, and loss scale. These statistics drive responses such as gradient clipping, update skipping, and checkpoint restarts~\cite{takase2025spike, huang2025spam}. 

Unfortunately, these signals are often too sparse, too indirect, or too coarse. First, downstream benchmarks require extra model execution, so they run infrequently. Second, held-out loss is cheap but indirect: two models with nearly identical loss can differ substantially downstream~\cite{liu2023samepretrainingloss}. Third, training loss and other health statistics compress the entire model into a handful of numbers. A fault confined to a single layer, head, or expert can leave them virtually unchanged. By the time they react, the problem has typically already disrupted the global optimization.

\subsection{Fine-Grained Signals from Model Internals}
\label{sec:bg-observing}

Recent work derives training signals directly from model internals such as
hidden states, router decisions, expert outputs, gradients, and parameter
updates. Unlike loss, these signals are tied to specific layers, heads, or
experts, so they
can also indicate where a problem occurs.
Following the quality and health questions in Section~\ref{sec:bg-monitoring},
we group them by what they reveal. Table~\ref{tab:internal-signals} lists
representative examples.

\begin{packeditemize}
    \item \emph{Learning progress.} Internal signals can show what a model is learning
between benchmark evaluations. The local intrinsic dimension of hidden states
tracks grokking, convergence, and overfitting in the settings
studied~\cite{NEURIPS2025_61c2c633}. In MoE models, the sequence of experts a
sample visits across layers tracks the transition from memorization to
generalization~\cite{li2026grokking}, and router assignments in OLMoE show
experts specializing by domain and vocabulary early in
pretraining~\cite{muennighoff2025olmoe}.
\item \emph{Numerical stability.} Other signals localize instability that global
statistics only summarize. During OPT-175B training, loss divergence coincided
with a spike in final-layer activation
norm~\cite{zhang2022optopenpretrainedtransformer}, and large hidden-state
variance across the layers of Pre-LN transformers has been linked to training
instability~\cite{kim2025periln}. A low-precision FlashAttention failure has
been traced to biased rounding errors that accumulate along low-rank
directions in Q/K updates~\cite{qiu2026lowprecision}. A spectral monitor that
measures how concentrated consecutive Q/K updates are flags this failure before
loss or global gradient norm does in fault-injection
experiments~\cite{huang2026mechanismmonitors}.
\item \emph{Silent faults.} Some bugs have little effect on the loss. A checkpoint-loading bug
can duplicate expert functions~\cite{megatron8045}, and centered kernel
alignment (CKA) between expert outputs~\cite{do-etal-2025-simsmoe} reveals this
duplication even when aggregate loss changes only modestly.
\end{packeditemize}

As the last column of Table~\ref{tab:internal-signals} shows, most of these
signals combine values across tokens, layers, experts, or training steps,
rather than reading a single tensor at a single point.

\textbf{\em Computing these signals continuously requires observing
model-internal values throughout training.} This is considerably harder than logging a scalar, since the values are large, short-lived, and distributed across
GPUs, and moving
them off the GPU competes with training for the same hardware.

\begin{figure}[t]
  \centering
  \includegraphics[width=\columnwidth]{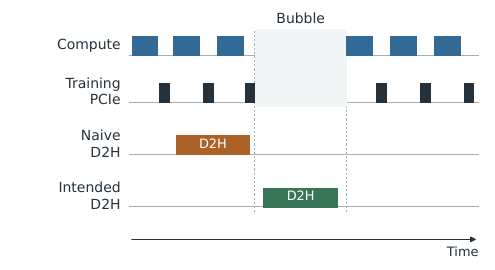}
  \vspace{-7mm}
  \caption{Training computation and PCIe traffic occur in bursts.
  Naive observation D2H overlaps training traffic; the intended placement
  moves the same-length transfer into a bubble, which MINT treats as a
  transfer window.}
  \label{fig:pcie-bursting-contention}
  \vspace{-5mm}
\end{figure}

\begin{figure*}[t]
  \centering
  \includegraphics[width=\textwidth]{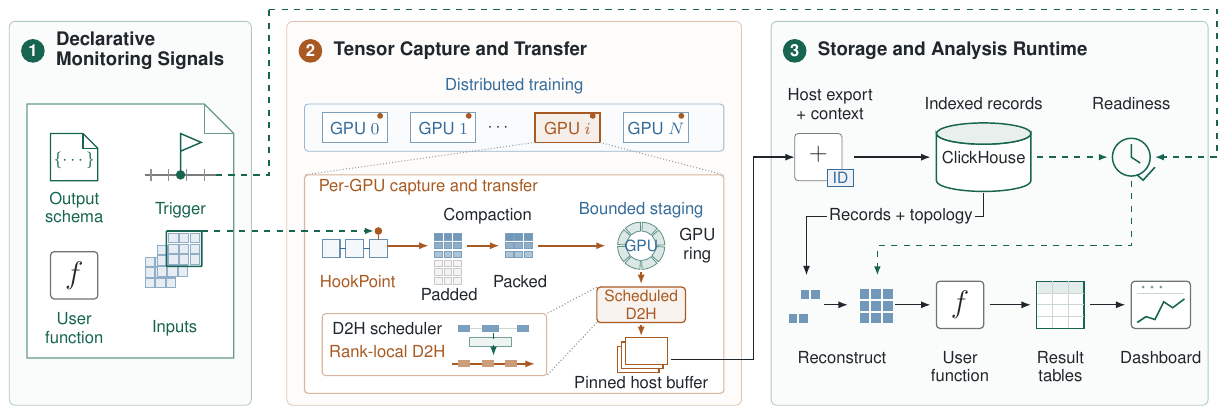}
  \vspace{-7mm}
  \caption{MINT system overview: \textbf{(1)} declarative Signals,
  \textbf{(2)} tensor capture and transfer, and \textbf{(3)} storage and
  analysis.}
  
  \label{fig:mint-system-overview}
\end{figure*}

\noindent\textbf{Distribution of internal values.}
Large models combine data (DP), tensor (TP), pipeline (PP), and
expert (EP) parallelism~\cite{NIPS2012_6aca9700,megatron-lm,NEURIPS2019_093f65e0,
10.1145/3341301.3359646,pmlr-v139-narayanan21a,
10.1145/3458817.3476209,3586589.3586709}, so a
layer's values are typically split, replicated, or routed across many GPUs.
Each value also lives in GPU memory only briefly before training frees or
overwrites it.

\noindent\textbf{Interference from offloading.}
Training communication, including collectives, pipeline transfers, and expert
All-to-All, often sits on the critical
path~\cite{10.1145/3458817.3476209,deepep2025} and arrives in recurring bursts
within each iteration~\cite{11244782,wu2026dualpathbreakingstoragebandwidth,gemini-sosp23}.
Copying internal values to the host (D2H) adds traffic on the GPU's PCIe link,
which in common GPU servers also carries inter-node traffic to the NIC. A copy
issued during a burst can delay training, whereas the same copy issued between
bursts does not (Figure~\ref{fig:pcie-bursting-contention}).

\noindent\textbf{Limitations of framework hooks.}
Framework hooks run a Python callback when a module executes, which implicitly
assumes that each callback sees a value exactly once, at the moment the GPU
produces it. Common execution features break this assumption. CUDA work runs asynchronously, so a hook's execution on the CPU
says little about when the corresponding GPU work or communication completes.
Activation recomputation re-runs parts of the forward pass during
backward~\cite{MLSYS2023_80083951}, so a hook can fire twice for the same
value. Iteration retries produce observations from separate attempts of the
same iteration. CUDA Graphs replay recorded GPU work without rerunning Python,
so hooks do not fire at all during replay.

\subsection{Related Work and Limitations}

Several classes of systems expose parts of a model's internal state, but none
support low-overhead, user-defined analysis of that state during distributed
training.

\noindent\textbf{Framework and model-analysis tools.}
PyTorch hooks~\cite{3454287.3455008} expose module inputs, outputs, and
gradients, and Amanda~\cite{10.1145/3617232.3624864} instruments operator-level
values across PyTorch and TensorFlow. Hugging Face models~\cite{wolf-etal-2020-transformers} return fixed forward
outputs. Interpretability tools such as
NNsight~\cite{DBLP:conf/iclr/Fiotto-KaufmanL25},
TransformerLens~\cite{nanda2022transformerlens}, and
TorchLens~\cite{Taylor2023} record, cache, or intervene on activations;
Comgra~\cite{dietz2024comgra} captures selected training snapshots; and
FlexModel~\cite{choi2023flexmodel} retrieves and edits activations in
distributed deployments. These tools make internal values accessible, but
they either leave delivery and storage to the user or inherit the hook
limitations described in
Section~\ref{sec:bg-observing}. Our evaluated baselines slow training
substantially when used to stream tensors
(Section~\ref{sec:overhead}). Inference-side tools and features such as
DMI-Lib~\cite{yu2026enablingperformantflexiblemodelinternal}, vLLM
Hook~\cite{ko2026vllm}, and TensorRT-LLM's Additional Outputs
feature~\cite{trtllm} capture or offload internal tensors during serving
rather than training.

\noindent\textbf{Training correctness monitors.}
TrainCheck~\cite{TrainCheckOSDI2025} checks inferred training invariants,
OpGuard~\cite{318527} locates the first bitwise divergence between two
executions, and AEGIS~\cite{318525} detects silent data corruption online.
They catch important failures, but the invariants or fingerprints they keep
are insufficient for user-defined signals.

\noindent\textbf{Performance instrumentation.}
KPerfIR~\cite{308720}, NeutriNo~\cite{308734}, and conventional profilers show
where execution time and resources go, down to individual kernel regions. Training diagnosis systems detect faulty machines, slow iterations, and
regressions from infrastructure metrics, communication timing, or
traces~\cite{minder-nsdi25,holmes-nsdi25,flare-nsdi26}. These tools focus on infrastructure faults rather than the model's
numerical state.

\noindent\textbf{Scheduling auxiliary training traffic.}
Checkpointing systems also hide data movement behind
training~\cite{checkfreq-fast21,gemini-sosp23}. Gemini, for example, profiles idle network spans once with checkpointing
disabled and fills them using a static transfer-time model. Monitoring payload
volume can vary over the course of training and cause sustained shifts in
contention from other ranks' D2H copies and host-side export. Fixed transfer
budgets do not track the resulting changes in window capacity. MINT instead
tracks window boundaries on the GPU, even under CUDA Graph replay, and adapts
each window's byte budget using transfer-completion feedback.

\section{Overview}

\subsection{MINT Architecture}
\label{sec:mint-overview}

MINT structures online monitoring as three steps
(Figure~\ref{fig:mint-system-overview}), each addressing one of the
challenges in Section~\ref{sec:challenges}:
\begin{packeditemize}
  \item \textbf{Declaring signals (C1).} A \texttt{Signal} states its inputs,
  trigger, numerical transform, and output schemas, and MINT derives the
  required HookPoints and analysis schedule from it
  (Section~\ref{sec:signal-interface}).
  \item \textbf{Capturing and transferring tensors (C2).} Rank-local capture
  compacts requested values into a bounded GPU ring, and a scheduler moves
  them to pinned host memory in recurring windows that avoid critical training
  communication (Section~\ref{sec:capture-transfer}).
  \item \textbf{Storing and analyzing records (C3).} Export workers store
  records with their runtime context in ClickHouse~\cite{10.14778/3685800.3685802}, and the analysis runtime
  checks completeness and reconstructs distributed inputs before invoking the
  user function (Section~\ref{sec:storage-analysis}).
\end{packeditemize}

\subsection{Challenges}
\label{sec:challenges}

\noindent\textbf{C1: Analyses span execution scopes that hooks do not.}
A hook exposes one rank-local tensor at one execution point, but useful
analyses combine observations across layers, samples, ranks, and iterations.
Expert-pair similarity, for example, compares two experts' outputs on the
same tokens every $k$ iterations. On hooks alone, each such analysis must
hand-write its own selection, buffering, and triggering logic, which ties it
to hook placement and the structure of the training loop, and this cost
multiplies with every new signal. Users should instead declare what an
analysis consumes and when it runs, and write only the numerical computation.

\noindent\textbf{C2: Moving values off the GPU without slowing training.}
Captured values must be saved before training overwrites them and then moved
to the host. Copying synchronously stalls training. Copying asynchronously as
soon as data is ready collides with training communication, which arrives in
bursts and shares the PCIe link with D2H copies
(Section~\ref{sec:bg-observing}, Figure~\ref{fig:pcie-bursting-contention}).
In our measurements, copies issued this way overlap training communication
for 92.71\% of their active time
(Section~\ref{sec:ablation}). Buffering on the GPU until later
runs into memory limits. The remaining option, copying in the windows between bursts, is itself
challenging. The CPU cannot see when a window opens or closes on the GPU, especially
under CUDA Graph replay; the number of bytes that fit varies with window length
and contention; and small copies waste bandwidth, while large ones cannot be
interrupted when a window closes. MINT must therefore bound GPU buffering, find
recurring windows, and learn how much data each one can carry.

\noindent\textbf{C3: Turning delivered records into analysis inputs.}
Records reach storage independently, so the end of an iteration does not mean
its data is queryable. Distributed execution also fragments each observation. Tensor and sequence
parallelism split different
dimensions~\cite{MLSYS2023_80083951}, and expert parallelism routes tokens
across ranks, so capture yields slices, replicas, and expert-routed rows.
Naively concatenating them duplicates replicas or mixes experts; expert-pair
similarity, for instance, first requires realigning both experts' outputs to
the same source tokens. Recomputation, retries, and CUDA Graph replay, which
skips the CPU step where context is normally attached, further risk mixing
data across invocations, attempts, or iterations. MINT must therefore carry
identity with every record, detect when inputs are complete, and reconstruct
aligned tensors before running an analysis.

\section{MINT Design}

As a running example, we follow the routing-pathway metric
(Table~\ref{tab:internal-signals}), which reads router logits sharded across
all MoE layers and ranks.

\subsection{Declarative Monitoring Signals}
\label{sec:signal-interface}

A \texttt{Signal} describes an analysis by its input queries, trigger,
numerical transform, and outputs. Input queries select observations across
HookPoints and training iterations, the trigger specifies when the analysis
runs, and the user-defined transform specifies what it computes.

\noindent\textbf{Declaring inputs and results.}
Each input declaration selects a collection of rows from stored tables or
another Signal's output. Structured selectors specify the required fields, filters,
and history. Each collection becomes one argument to the user's transform,
in declaration order. The transform returns row collections that match its
declared output schemas, and table outputs make these results available for
queries and visualization. At startup, MINT reads each Signal's YAML
configuration and enables the capture hooks that its inputs and helper
dependencies require. Appendix~\ref{app:monitoring-interface} lists the
implemented events, observation families, and user-function interfaces.

For the running example, the following Signal reads reconstructed router tensors at the
end of validation and stores a pathway metric (abridged):
\begin{center}
\begin{minipage}{\linewidth}
\footnotesize
\begin{verbatim}
signals:
  - name: pathway_metric
    trigger: {event: validation_end}
    inputs:
      - from: {signal: merge_token_shards}
        where: {act_name: router_logits}
        scope: {event: current}
    transform: analysis:pathway_metric
    output:
      - table: pathway_metrics
        columns:
          - {name: distance,
             type: Float64}
\end{verbatim}
\end{minipage}
\end{center}
Here, \texttt{merge\_token\_shards} names the output of a helper Signal that
merges distributed token shards into tensors for analysis
(Section~\ref{sec:distributed-inputs}).
The transform receives router tensors with their sample, layer, and execution
coordinates. The user-defined computation can assemble the per-layer expert
lists into pathway strings, measure their edit distance as
in~\cite{li2026grokking}, and return the metric rows to store.

\noindent\textbf{Events and input contracts.}
A Signal's trigger specifies when and how often the analysis runs.
The running example triggers at \texttt{validation\_end};
\texttt{every\_n\_iterations:} $k$ instead runs an analysis every $k$ training
iterations. When a Signal requires another Signal's output, the runtime
executes that dependency first.
Execution waits until all required inputs, including those used by helpers,
are ready, because the triggering event alone does not guarantee that
asynchronous exports are queryable.
Section~\ref{sec:storage-analysis} explains how the runtime fulfills this
contract.

\subsection{Internal Tensor Capture and Transfer}
\label{sec:capture-transfer}

MINT separates capture from transfer. Capture saves each value into GPU
staging as soon as training produces it (Section~\ref{sec:capture}), and a
scheduler later moves it to the host
(Section~\ref{sec:d2h-scheduling}).

\subsubsection{HookPoint Capture and Compaction}
\label{sec:capture}

At each HookPoint, MINT copies the requested payload into a bounded
per-device GPU ring with a device-to-device copy, so training can reuse the
original tensor. This copy is cheap. On H100 GPUs, ring production reaches about 1.1~TB/s,
compared with about 55~GB/s for D2H. The ring absorbs rate
differences between capture and transfer and applies backpressure when full.
Before writing, the producer removes padding and packs only the regions an
analysis needs, such as selected source tokens and the outputs of the experts
they were routed to. A metadata channel propagates the required token counts
and region boundaries across pipeline stages.

Capture also handles the execution features described in
Section~\ref{sec:bg-observing}. It distinguishes recomputed invocations and can
drop them, and installs hooks before CUDA Graph recording so that capture
replays with the graph. Section~\ref{sec:storage-analysis} describes how
execution context, including attempt IDs that distinguish retries, is
associated with captured values.

\subsubsection{Device-to-Host Transfer Scheduling}
\label{sec:d2h-scheduling}

\begin{figure}[t]
  \centering
  \includegraphics[width=\columnwidth]{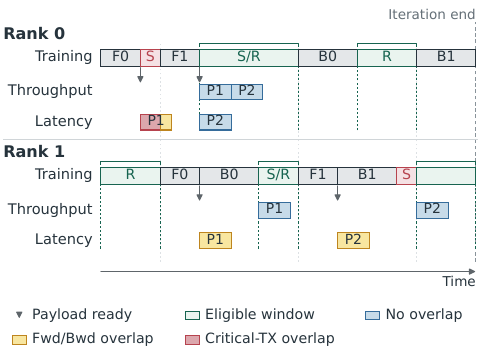}
  \vspace{-3mm}
  \caption{Rank-local transfer scheduling in throughput and latency modes.
  F denotes forward computation, B backward computation, S send, and R receive;
  S/R denotes a combined send/receive operation. Digits 0 and 1 identify
  microbatches; P1 and P2 identify payloads within each rank.}
  \vspace{-3mm}
  \label{fig:rank-local-scheduling}
\end{figure}

\emph{Latency mode} transfers each payload as soon as it is ready.
\emph{Throughput mode} confines transfers to recurring windows that avoid
training communication and learns how many bytes each window can carry
(Figure~\ref{fig:rank-local-scheduling}). We use latency mode for
periodic validation, where monitoring overhead is amortized over intervening
training iterations; throughput mode prioritizes low overhead during training.

\noindent\textbf{Rank-local scheduling.}
Within a node, GPUs communicate over NVLink/NVSwitch; across nodes, each GPU
reaches its NIC through its own PCIe leaf (as in our testbed), so cross-node training traffic
never touches host-facing links or host memory. A D2H copy therefore conflicts
with training only at the source GPU and its leaf, and each rank can schedule
its own copies without coordination. On a single node, throughput mode mainly
avoids the small D2H copies that training itself issues, such as gradient
statistics and token-dispatch metadata. Remaining contention among ranks and
with host-to-storage export, at PCIe switches, CPU I/O, and host memory, is
absorbed through completion feedback.

\noindent\textbf{Transfer windows.}
Training repeats the same schedule every iteration; Gemini, for example,
measures under 10\% variation in its traffic timeline across
iterations~\cite{gemini-sosp23}. MINT therefore derives each rank's windows
once from its operation order, communication, and dependencies, and reuses
them. A window closes before the next point where the
rank may issue critical communication. A \emph{transmit-free (TX-free) window} contains no
outgoing training traffic from the rank; a \emph{dependency-wait window} may
contain some, but the rank is already blocked on a paired receive. In
pipeline parallelism, receive-only operations expose the
former and eligible combined send/receive operations the latter. To track boundaries despite asynchronous submission and CUDA Graph replay,
markers on the compute stream advance a CPU-visible counter as the GPU reaches
each boundary.

\noindent\textbf{Learning byte grants.}
For each window position, the controller searches for the largest transfer
that completes before the window closes. It starts by granting all ready
bytes. An on-time completion sets a safe lower bound and an overrun sets an
unsafe upper bound. The controller halves the grant when it has only an upper
bound, bisects when it has both, and probes a larger grant from measured
throughput after an early completion. Contradicted bounds are discarded so the
grant tracks changing capacity, and retries after an overrun are delayed.
MINT therefore needs no offline profile, reference run, or hand-tuned
transfer size.

\subsection{Storage and Analysis Runtime}
\label{sec:storage-analysis}

\begin{figure}[t]
  \centering
  \includegraphics[width=\columnwidth]{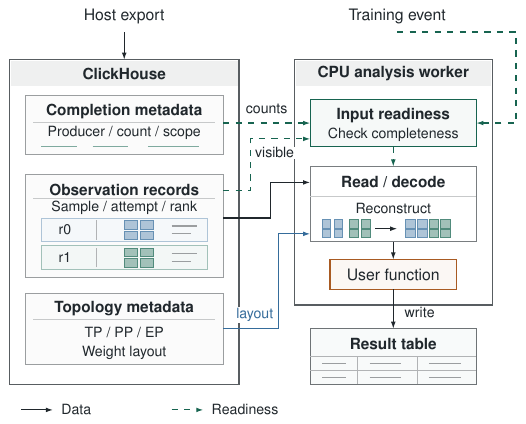}
  \vspace{-5mm}
  \caption{Storage and analysis runtime. Solid arrows show data access or
  movement; dashed arrows show readiness dependencies. Colored fragments
  illustrate distributed input reconstruction.}
  \vspace{-4mm}
  \label{fig:storage-analysis-runtime}
\end{figure}

The Storage and Analysis Runtime turns payloads in host memory into queryable
analysis results in three steps. It stores each payload with the context
needed to interpret it, waits until an analysis has all of its inputs, and
reconstructs distributed inputs before running the user function
(Figure~\ref{fig:storage-analysis-runtime}).

\noindent\textbf{Storing records with their context.}
After D2H completes, host export workers attach runtime metadata to each
payload and batch-insert the resulting records into ClickHouse, which indexes
them for retrieval. The metadata captures four kinds of context:
the HookPoint where the value was captured, the training data it describes,
the execution occurrence that produced it, and its placement in a distributed
tensor. For example, \texttt{sample\_index}, \texttt{attempt\_id}, and
\texttt{shard\_rank} identify an observation's sample, execution attempt,
and shard. MINT also records each observation's phase (training, validation,
or testing) and which attempt of each iteration was accepted.
Separate topology metadata records partition sizes, group membership, and
expert placement. In eager mode, MINT attaches the current sample, iteration,
microbatch, and attempt identifiers to each payload directly. Under CUDA Graph
replay, no Python code runs at capture time, so MINT records the order of
capture operations when the graph is recorded and, before each replay,
prepares host-side metadata with the current identifiers in that order.
Export then pairs metadata with payloads in FIFO order. Appendix~\ref{app:stored-records} lists the record categories and fields.

\noindent\textbf{Establishing input completeness.}
Because records reach storage independently, MINT verifies that an analysis's
inputs are complete before running it. At the end of each iteration or phase,
each rank reports how many records it produced, and a storage-side worker
waits until the number of unique stored records matches the reported count for
every participating rank, including records required by dependent Signals.

\noindent\phantomsection\textbf{Reconstructing inputs and running analyses.}
\label{sec:distributed-inputs}
The analysis worker then retrieves and decodes the selected records and
reassembles them with reconstruction helpers that follow the tensor layout in
the topology metadata: disjoint shards are concatenated, replicas are
deduplicated, and partial results are summed. Token-slice helpers, such as \texttt{merge\_token\_shards} for router
logits, order disjoint token ranges, and vocabulary and weight helpers assemble their
partitions while respecting replica ownership. Expert-output reconstruction
uses routing metadata to restore source-token order while keeping experts
separate; for analyses such as CKA, it also uses routing weights to recover
unweighted expert activations. Reconstructed rows drop producer and shard
axes but keep sample, layer, and execution coordinates, so different DP
samples, attempts, and invocations are never merged. The worker passes the
resulting collections to the user function in declaration order and writes
the returned rows to the declared result tables.  Appendix~\ref{app:reconstruction-helpers}
lists the built-in helpers.

\section{Implementation}

MINT implements capture and transfer in CUDA/C++, Megatron integration and
analysis in Python, and storage on ClickHouse. It comprises about 11.7K lines
of CUDA/C++ and 27.6K lines of Python, including 1.8K lines inside Megatron.

\noindent\textbf{Megatron integration.}
Our Megatron fork adds calls at HookPoints, microbatch
boundaries, iteration attempts, and transitions between training, validation,
and testing.
A Python integration package resolves declared Signal inputs to the required
hooks at startup, installs and configures them, and supplies runtime context
and lifecycle events for recomputation, retries, and CUDA Graph replay.

\noindent\textbf{Runtime implementation.}
A C++ transfer thread applies the transfer policy and submits asynchronous
D2H copies into pinned memory. It reads window boundaries from the
CPU-visible counter that compute-stream markers advance
(Section~\ref{sec:d2h-scheduling}). Host export workers batch records
for ClickHouse, and a Python CPU worker loads Signal YAML, validates
declarations, constructs input queries, and runs analyses using the helpers
and readiness checks described in Section~\ref{sec:storage-analysis}.

\section{Evaluation}
\providecommand{\EvalPerfValue}[2]{\csname evalperf@#1@#2\endcsname}
\expandafter\def\csname evalperf@unmonitored@sequence_length\endcsname{4,096}
\expandafter\def\csname evalperf@unmonitored@global_batch_size\endcsname{64}
\expandafter\def\csname evalperf@unmonitored@micro_batch_size\endcsname{1}
\expandafter\def\csname evalperf@storage_host@overhead_pct\endcsname{0.0020}
\expandafter\def\csname evalperf@storage_clickhouse@overhead_pct\endcsname{0.013}

\newcommand{\ResultValue}[1]{\csname result@#1\endcsname}
\expandafter\def\csname result@qwen_hs_mint\endcsname{0.002}
\expandafter\def\csname result@qwen_quality_mint\endcsname{2.04}
\expandafter\def\csname result@next_quality_mint\endcsname{3.08}
\expandafter\def\csname result@next_quality_pytorch\endcsname{4.80}
\expandafter\def\csname result@qwen_health_async\endcsname{130.76}
\expandafter\def\csname result@next_router_mint\endcsname{1.94}
\expandafter\def\csname result@next_qk_pytorch\endcsname{7.53}
\expandafter\def\csname result@next_health_mint\endcsname{0.47}
\expandafter\def\csname result@next_health_pytorch\endcsname{32.10}
\expandafter\def\csname result@next_ep_mint\endcsname{4.85}
\expandafter\def\csname result@olmoe_hs_sync\endcsname{71.42}
\expandafter\def\csname result@olmoe_ep_async\endcsname{37.70}
\expandafter\def\csname result@olmoe_quality_pytorch\endcsname{2.52}
\expandafter\def\csname result@olmoe_ep_mint\endcsname{3.23}
\expandafter\def\csname result@olmoe_health_mint\endcsname{1.06}
\expandafter\def\csname result@qwen_quality_amortized\endcsname{0.040}
\expandafter\def\csname result@next_quality_amortized\endcsname{0.065}
\expandafter\def\csname result@olmoe_quality_amortized\endcsname{0.017}

We evaluate MINT on a 32-GPU H100 cluster and in simulation, and show that:
\begin{packeditemize}
  \item \textbf{Overhead is low:}
  \ResultValue{qwen_hs_mint}--\ResultValue{next_router_mint}\% per signal versus
  \ResultValue{next_qk_pytorch}--\ResultValue{olmoe_hs_sync}\% for hook-based
  tools (Section~\ref{sec:overhead}).
  \item \textbf{Signals are informative:} they track downstream scores better
  than validation loss and catch both studied faults at the first affected iteration
  (Section~\ref{sec:monitoring-eval}).
  \item \textbf{Scheduling avoids training traffic:} D2H overlap with training communication
  drops from 92.71\% (latency mode) to 7.76\% (Section~\ref{sec:ablation}).
  \item \textbf{Scalability:} simulated overhead is at most 0.12\% at up to 8,192 GPUs
  (Section~\ref{sec:scalability}).
\end{packeditemize}

\subsection{Experimental Methodology}

\noindent\textbf{Testbed and workload.}
Our testbed has four InfiniBand-connected servers, each with eight NVIDIA
H100-80GB SXM5 GPUs, eight ConnectX-7 400-Gb/s NICs, and NVLink 4.0
(900 GB/s bidirectional intra-node bandwidth).
We evaluate Qwen3-30B-A3B, Qwen3-Next-80B-A3B~\cite{qwen3technicalreport},
and OLMoE-1B-7B~\cite{muennighoff2025olmoe}
with the configurations in Table~\ref{tab:overhead-model-configs}.
Each Qwen pipeline stage spans two nodes for expert dispatch; TP groups stay
within a node. All models use BF16 forward/backward computation, FP32 Adam
master weights and states, TP sequence parallelism, all-to-all token dispatch,
and Megatron's distributed optimizer with overlapped gradient reduce-scatter
and parameter all-gather. We disable activation and optimizer offloading as well as activation
recomputation.
Runs start from random initialization and use the same
FineWeb-Edu~\cite{lozhkov2024fineweb-edu} sample order, with sequence length \EvalPerfValue{unmonitored}{sequence_length},
microbatch size \EvalPerfValue{unmonitored}{micro_batch_size} per rank, and
global batch size \EvalPerfValue{unmonitored}{global_batch_size}.
Qwen3-Next's Q/K capture covers only standard-attention layers.

\begin{table}[t]
  \centering
  \caption{Model configurations and unmonitored throughput
  for the overhead evaluation
  on H100 SXM5 GPUs. GDN denotes gated-delta-network layers and std. denotes
  standard attention (with output gating in Qwen3-Next); ETP denotes expert
  tensor parallelism and Expert-DP the data-parallel degree of expert layers.
  Qwen3-Next additionally has one shared expert. Microbatch counts are per
  iteration.}
  \label{tab:overhead-model-configs}
  \scriptsize
  \setlength{\tabcolsep}{2pt}
  \renewcommand{\arraystretch}{1.2}
  \begin{tabular*}{\columnwidth}{@{\extracolsep{\fill}}lccc@{}}
    \toprule
    & Qwen3-30B & Qwen3-Next & OLMoE \\
    \midrule
    Nodes / GPUs & 4 / 32 & 4 / 32 & 1 / 8 \\
    MoE layers & 48 & 48 & 16 \\
    Hidden width & 2048 & 2048 & 2048 \\
    Attention & Standard & 36 GDN + 12 std. & Standard \\
    Routed experts / top-$k$ & 128 / 8 & 512 / 10 & 64 / 8 \\
    Dense TP / PP / DP & 8 / 2 / 2 & 8 / 2 / 2 & 2 / 1 / 4 \\
    EP / ETP & 16 / 1 & 16 / 1 & 1 / 2 \\
    Expert-DP & 1 & 1 & 4 \\
    Microbatches / DP replica & 32 & 32 & 16 \\
    \midrule
    Training throughput (tokens/s) & 20,095 & 7,820 & 76,255 \\
    Validation throughput (tokens/s) & 63,468 & 23,383 & 168,684 \\
    \bottomrule
  \end{tabular*}
\end{table}

\noindent\textbf{Capture and comparison protocol.}
Dropless training uses Transformer Engine CUDA Graphs for \texttt{attn},
\texttt{moe\_preprocess}, and \texttt{moe\_router} in MINT and unmonitored
Megatron-LM. PyTorch-Hook and NNsight require eager execution because they capture in
Python. Held-out validation uses the same batch and sequence sizes and
runs eagerly for every method because Megatron enables Transformer Engine CUDA Graph replay only in training mode.
We compare MINT against unmonitored Megatron-LM, PyTorch-Hook, and NNsight
with synchronous or asynchronous GPU-to-CPU transfers. For each of three runs, we discard ten warm-up iterations, which
also cover grant learning, and compute throughput over iterations 11--15. We measure overhead against one unmonitored training
baseline per model and a separate forward-only validation baseline. Table~\ref{tab:overhead-model-configs}
gives baseline throughput; Appendix~\ref{app:unmonitored-baselines} also reports
the corresponding mean iteration times.
MINT uses 4~GiB GPU and pinned host buffers per rank (5\% of an H100's
memory), except for full expert-output capture
(Section~\ref{sec:full-capture-stress}), and runs with the same batch and
parallelism settings as the unmonitored baseline. Validation capture
uses latency mode with 50~ms polling.

\noindent\textbf{Supported signals.}
MINT captures hidden states, Q/K/V and MLP intermediates, router logits,
weighted expert outputs and dispatch inverse maps (which map routed rows back
to their source tokens), vocabulary logits, Q/K weights, losses, gradient
norms, and training events; additional HookPoints can capture values directly
or after rank-local compaction. PyTorch hooks and NNsight can capture during
distributed training and recomputation, but only MINT also captures during
CUDA Graph replay and automatically attaches recomputation, shard, retry, and
phase identity to each record.
Table~\ref{tab:execution-coverage} compares the execution modes each capture
method supports and the training context it attaches to captured records.

\begin{table*}[t]
  \centering
  \caption{Supported execution modes and training context automatically
  attached to captured records. $\checkmark$: provided; $\times$: not provided.
  Phase identification distinguishes training, validation, and testing.
  The NNsight row covers synchronous and asynchronous capture.}
  \label{tab:execution-coverage}
  \small
  \begin{tabular}{@{}lcccccc@{}}
    \toprule
    & \multicolumn{2}{c}{Execution modes}
    & \multicolumn{4}{c}{Automatically attached context} \\
    \cmidrule(lr){2-3}\cmidrule(l){4-7}
    Method & Eager & \shortstack{CUDA Graph\\replay}
    & \shortstack{Recomputation\\identity}
    & \shortstack{Distributed\\shard coordinates}
    & \shortstack{Retry\\identity}
    & \shortstack{Phase\\identification} \\
    \midrule
    PyTorch hooks & $\checkmark$ & $\times$ & $\times$ & $\times$ & $\times$ & $\times$ \\
    NNsight & $\checkmark$ & $\times$ & $\times$ & $\times$ & $\times$ & $\times$ \\
    MINT & $\checkmark$ & $\checkmark$ & $\checkmark$ & $\checkmark$ & $\checkmark$ & $\checkmark$ \\
    \bottomrule
  \end{tabular}
\end{table*}

\subsection{Monitoring Overhead}
\label{sec:overhead}

Because the tools persist data in different formats, overhead comparisons stop at equivalent CPU-ready observations;
Section~\ref{sec:ablation} measures persistence separately.

\begin{figure*}[!t]
  \centering
  \includegraphics[width=\textwidth]{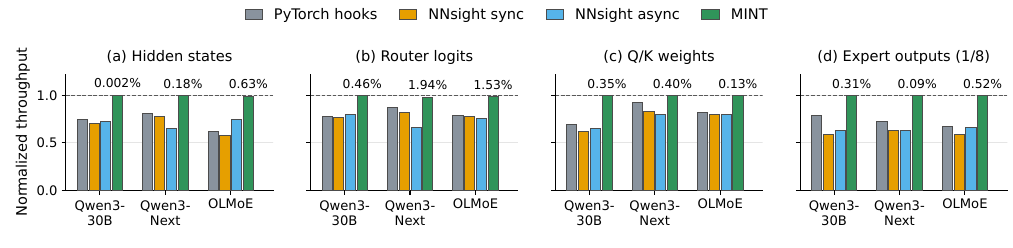}
  \vspace{-10mm}
  \caption{Standalone capture overhead across three models: (a) hidden states,
  (b) router logits, (c) Q/K weights, and (d) expert outputs for one-eighth of
  source tokens. Normalized throughput is the ratio of monitored to unmonitored throughput; higher is better. MINT labels report overhead relative to the unmonitored training baseline.}
  \label{fig:e2e-overhead}
  \vspace{-2mm}
\end{figure*}

\noindent\textbf{Standalone signals.}
We capture hidden-state inputs before the first normalization across all
layers, pipeline stages, valid tokens, and microbatches; Q/K projection
weights; raw pre-routing logits from every MoE layer; or weighted expert
outputs for one-eighth of source tokens. Expert capture includes token
selection, all routed contributions per selected token, expert IDs, and
alignment metadata.
Across the twelve model/workload combinations in
Figure~\ref{fig:e2e-overhead}, MINT adds
\ResultValue{qwen_hs_mint}--\ResultValue{next_router_mint}\% overhead,
versus \ResultValue{next_qk_pytorch}--\ResultValue{olmoe_hs_sync}\%
for PyTorch-Hook and NNsight.

\begin{figure}[!tb]
  \centering
  \includegraphics[width=\columnwidth]{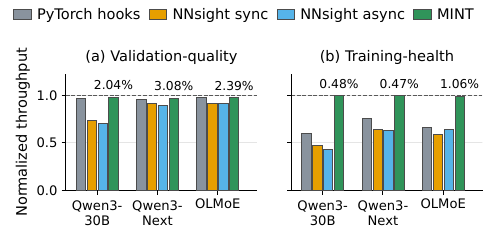}
  \caption{Capture overhead for (a) the validation-quality combination and
  (b) the training-health combination. Normalized throughput is the ratio of
  monitored to unmonitored throughput; higher is better. Panel (a) uses each
  model's unmonitored forward-only validation baseline. Panel (b) uses the
  same unmonitored training baselines as Figure~\ref{fig:e2e-overhead}.
  MINT overhead labels are relative to these respective baselines.}
  \label{fig:combination-overhead}
\end{figure}

\noindent\textbf{Validation-quality combination.}
The validation-quality combination captures final-layer residual outputs
before final RMSNorm, raw router logits, per-sample loss, and valid-token
counts.
Validation-quality capture adds
\ResultValue{qwen_quality_mint}--\ResultValue{next_quality_mint}\% per
validation pass, versus
\ResultValue{olmoe_quality_pytorch}--\ResultValue{next_quality_pytorch}\%
for PyTorch-Hook.
Figure~\ref{fig:combination-overhead}(a) compares all four methods
against each model's unmonitored forward-only validation baseline.

With 32 validation iterations per 500 training iterations for Qwen
(Megatron-Bridge recipes~\cite{megatronbridgerecipes}) or per 2,000 for
OLMoE (the OLMoE-0125 recipe~\cite{olmoe0125recipe}
applied to our OLMoE-0924 workload), the estimated amortized cost of
validation monitoring is
\ResultValue{olmoe_quality_amortized}--\ResultValue{next_quality_amortized}\%
of unmonitored training-plus-validation time.
Appendix~\ref{app:amortized-validation-cost} gives the formula and
per-model calculations.

\noindent\textbf{Training-health combination.}
The training-health combination captures Q/K weights and sampled
expert outputs with source-token alignment metadata.
Training-health capture adds
\ResultValue{next_health_mint}--\ResultValue{olmoe_health_mint}\%, versus
\ResultValue{next_health_pytorch}--\ResultValue{qwen_health_async}\%
for the other methods.
Figure~\ref{fig:combination-overhead}(b) compares all four methods
against each model's unmonitored training baseline.

\noindent\phantomsection\textbf{Full-capture stress test.}
\label{sec:full-capture-stress}
Capturing weighted expert outputs and dispatch inverse maps for every source
token adds \ResultValue{olmoe_ep_mint}--\ResultValue{next_ep_mint}\%
overhead with 12~GiB GPU and pinned host buffers, versus at least
\ResultValue{olmoe_ep_async}\% for the baselines. Top-$k$ routing produces $k$
expert-output vectors per token, so the payload is $k$ times that of
pre-dispatch hidden states. Figure~\ref{fig:full-expert-overhead} in
Appendix~\ref{app:full-capture-stress} plots this stress test.

\subsection{Training Monitoring Evaluation}
\label{sec:monitoring-eval}

We use released OLMoE-1B-7B-0924 checkpoints~\cite{muennighoff2025olmoe}
in Megatron-LM, following checkpoint-based routing
studies~\cite{li2026grokking}. Quality monitoring replays 13 checkpoints
from 50k to 1.2M steps using fixed original validation data. Replay sees the same weights and inputs as the scheduled validation pass at
each step, so it yields the signals MINT would compute online. Its signals come from scheduled validation and require no extra model
executions. Health studies use controlled continuations
from the 50k checkpoint. Each comparison fixes the checkpoint revision, continuation length, data
cursor, validation cadence, and downstream evaluation schedule.

\subsubsection{Training Quality Monitoring}

We test whether internal geometry and routing signals reveal task-specific progress that aggregate validation loss obscures. We pool validation data from
OLMoE's S2ORC, Pile, and Dolma Reddit sources into 15 topic groups, fixing
inputs and sampled token positions across checkpoints. Four benchmarks cover
complementary tasks: ARC-E~\cite{clark2018thinksolvedquestionanswering}
(science questions), CommonsenseQA~\cite{talmor-etal-2019-commonsenseqa}
(commonsense), HellaSwag~\cite{zellers-etal-2019-hellaswag}
(event continuation), and WinoGrande~\cite{10.1145/3474381}
(reference resolution).

\begin{figure}[!tb]
  \centering
  \includegraphics[width=0.90\linewidth,trim=0 6bp 0 2bp,clip]{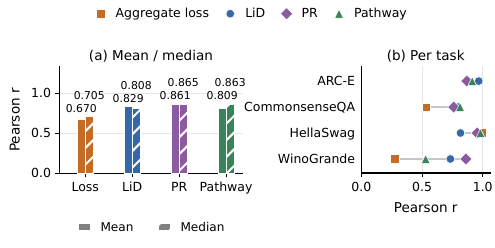}
  \vspace{-3mm}
    \caption{Quality monitoring over 600k--1.2M training steps.
    Pearson correlations with downstream scores: (a) taskwise mean and
    median; (b) individual tasks. Monitoring scores are negative aggregate
    validation loss, local intrinsic dimension (LiD), participation ratio (PR),
    and pathway edit distance.}
    \vspace{-3mm}
    \label{fig:quality-monitoring}
\end{figure}

\noindent\textbf{Signals and selection.}
From offloaded final-layer hidden states, we compute local intrinsic
dimension (LiD)~\cite{NEURIPS2025_61c2c633} and participation ratio
(PR)~\cite{Gao214262}, which summarizes how many covariance directions carry their variance;
raw router logits provide pathway edit distance~\cite{li2026grokking}.
Each monitor tracks one topic group per task.
Candidate-group selection uses metric--loss correlations over seven OLMoE
checkpoints (50k--600k) and signal stability across ten checkpoints of
FLAME-MoE-290M-1.3B, a smaller MoE model with 290M active and 1.3B total
parameters~\cite{kang2025flamemoetransparentendtoendresearch}.
Task mappings combine task--group similarity at FLAME's final checkpoint
with loss-based filtering over the OLMoE 50k--600k checkpoints.
The selected mappings remain fixed over the seven 600k--1.2M checkpoints
used to report correlations with downstream scores.
Appendix~\ref{app:quality-selection} gives the full selection procedure
and mappings.
Each monitoring score is the negated LiD, PR, or pathway distance of the selected group.

\noindent\textbf{Results.}
We compute Pearson correlations with downstream scores over seven
checkpoints from 600k to 1.2M, weighting tasks equally. The baseline is
negative token-weighted aggregate loss over all 38 domains from OLMoE's original validation sources.
Mean correlations are 0.829, 0.861, and 0.809 for LiD, PR, and pathway
distance, versus 0.670 for loss; medians are 0.808, 0.865, and 0.863,
versus 0.705 (Figure~\ref{fig:quality-monitoring}). 

\subsubsection{Training Health Monitoring}

Each study compares two 30-iteration continuations that share initial weights,
fresh Adam states, and checkpoint-aligned samples, with two 4096-token
sequences per iteration. Corruption begins at iteration 11.

\noindent\textbf{Q/K corruption.}
Using the original learning rate ($3.986\!\times\!10^{-4}$), the faulty run
adds a fixed rank-one perturbation to all 16 layer-1 Q-projection matrices
after each optimizer step in iterations 11--30.
MINT captures Q/K weights at the start and after every update, tagged with
iteration and layer identities. A CPU analysis applies the update-spectrum
monitor~\cite{huang2026mechanismmonitors}, which is motivated by structured numerical
errors~\cite{qiu2026lowprecision}. It measures how concentrated consecutive Q/K updates are through the
entropy and effective rank of their singular-value spectrum, both of which
drop when updates concentrate; Appendix~\ref{app:qk-update-spectrum}
gives the definitions.

\begin{figure}[t]
  \centering
  \includegraphics[width=0.44\textwidth,trim=0 11bp 0 4bp,clip]{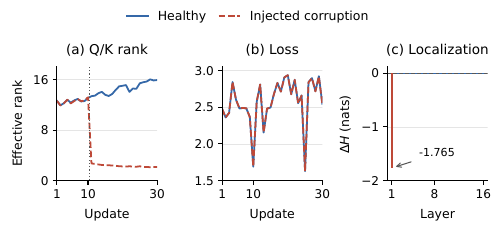}
  \vspace{-4mm}
  \caption{Q/K corruption detection and localization. (a) Layer-1 mean per-head
  effective rank. (b) Training loss. (c) Per-layer mean entropy difference
  (faulty minus healthy), iterations 11--30. Corruption begins at iteration 11.}

  \label{fig:health-monitoring}
\end{figure}

At iteration 11, layer 1's mean effective rank is 2.72 versus 13.36 in the
control. All 16 heads have lower entropy throughout iterations 11--30.
Mean entropy differs by $-1.765$ nats in layer 1 and at most 0.0141 nats
in absolute value elsewhere, localizing the corruption
(Figure~\ref{fig:health-monitoring}). Mean loss differs by only 0.036\%
over iterations 12--30.

\noindent\textbf{Expert duplication.}
Megatron-LM PR~\#8045~\cite{megatron8045} fixes a bug in which checkpoint identifiers load one expert's weights into
another expert's slot. We reproduce the defect
and evaluate the duplication pattern observed on one replica in a separate controlled
continuation; Appendix~\ref{app:expert-duplication} gives the
reproduction and training configurations.
After ten identical iterations, the faulty branch duplicates two of 64
expert slots per layer; both branches then train for twenty iterations.

Within each run, we align expert outputs by source token and divide out
routing weights. Each iteration records loss and mean linear centered
kernel alignment (CKA) for pairs $(0,32)$ and $(1,33)$ across all 16 layers.
At iteration 11, CKA is 0.999996 in the duplicated branch versus 0.50273
in the control; mean CKA over iterations 11--30 is 0.99879 versus 0.52596.
Mean loss differs by 0.982\% relative to the control.
Expert-output similarity exposes the duplication from the first affected iteration, while loss changes only modestly
(Figure~\ref{fig:health-expert-cka}).

\subsection{Ablation Studies}
\label{sec:ablation}
We evaluate the transfer-mode trade-off, scheduling effectiveness, and persistence overhead.

\begin{figure}[!tb]
  \centering
  \includegraphics[width=\columnwidth]{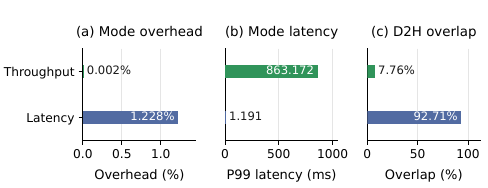}
  \caption{Transfer scheduling for hidden-state capture.
  (a--b) All-layer Qwen3-30B transfer-mode trade-off: overhead relative to
  unmonitored training and P99 capture-to-CPU-ready latency.
  (c) Fraction of MINT D2H active time overlapping training communication
  on Qwen3-30B; lower is better. We include compute-path outgoing NCCL
  operations and outgoing DMA, excluding receive-only operations and
  PP dependency waits. All panels compare throughput (top) and latency
  (bottom) modes.}
  \label{fig:ablation-transfer}
\end{figure}

\noindent\textbf{Transfer-mode trade-off.}
For all-layer Qwen3-30B hidden-state capture, throughput mode incurs
0.002\% training overhead and 863~ms P99 CPU-ready latency, versus
1.228\% and 1.19~ms in latency mode
(Figure~\ref{fig:ablation-transfer}a--b).

\noindent\textbf{Scheduling effectiveness.}
MINT's D2H transfers overlap selected training communication for 7.76\% of
their active time in throughput mode versus 92.71\% in latency mode.
Communication includes compute-path outgoing NCCL
and outgoing DMA, excluding receive-only operations and PP dependency waits.
For Figure~\ref{fig:ablation-transfer}c, we measure each GPU's
D2H/communication overlap duration without double-counting concurrent
communication. We sum these durations across 32 GPUs and divide by the
total D2H active duration across those GPUs.

\begin{figure}[!tb]
  \centering
  \includegraphics[width=\columnwidth]{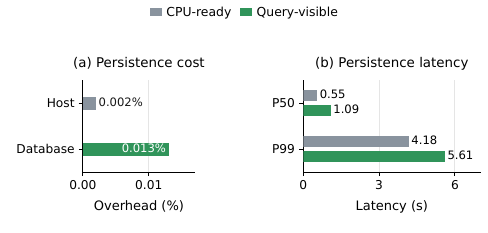}
  \caption{Persistence cost for hidden-state capture.
  (a) Overhead for CPU-ready host memory versus remote ClickHouse.
  (b) Capture-to-CPU-ready versus capture-to-query-visible latency
  at P50 and P99.}
  \label{fig:ablation-persistence}
\end{figure}

\noindent\textbf{Persistent storage overhead.}
Adding remote ClickHouse to the same hidden-state capture and host path
raises monitoring overhead from \EvalPerfValue{storage_host}{overhead_pct}\%
to \EvalPerfValue{storage_clickhouse}{overhead_pct}\%.
With ClickHouse export, P50/P99 latency is 0.55/4.18~s to CPU-ready memory and 1.09/5.61~s to
query visibility (Figure~\ref{fig:ablation-persistence}).

\subsection{Scalability}
\label{sec:scalability}

\begin{figure}[!htbp]
  \centering
  \includegraphics[width=0.48\textwidth,trim=0 14bp 0 1bp,clip]{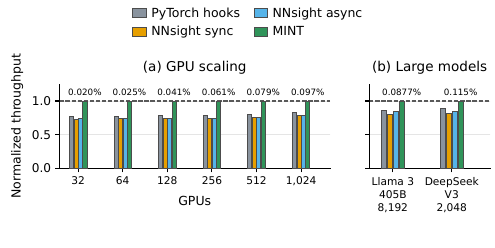}
  \caption{Simulated normalized throughput with hidden-state capture:
  (a) Qwen GPU scaling; (b) configurations modeled after Llama~3 405B and
  DeepSeek-V3. MINT labels report overhead (\%); counts below
  the model names indicate GPUs.}
  \label{fig:scalability}
\end{figure}

Our Phantora-based simulator~\cite{316690} evaluates hidden-state monitoring
without persistence. At the 32-GPU Qwen configuration, it reproduces the
measured method ranking by overhead. Predicted iteration durations differ
from measured durations by at most 6.01\% of the measured value, including
unmonitored training and all four monitoring methods.

Scaling Qwen from 32 to 1,024 GPUs with 32 microbatches per DP replica,
MINT retains 99.90--99.98\% of unmonitored throughput
(0.0204--0.0969\% overhead), versus 73.49--82.67\% for PyTorch hooks and
NNsight (Figure~\ref{fig:scalability}a). MINT and unmonitored training use
partial Transformer Engine CUDA Graphs; the other methods run eagerly.

For configurations modeled after Llama~3 405B~\cite{grattafiori2024llama3herdmodels}
on 8,192 H100 GPUs and DeepSeek-V3~\cite{deepseekai2024deepseekv3technicalreport}
on 2,048, predicted MINT overhead is 0.08772\% and 0.1154\%,
respectively, versus 15.421--24.456\% and 12.698--22.699\% for the other
methods (Figure~\ref{fig:scalability}b). All methods and unmonitored
controls in these two cases run eagerly with full per-layer activation
recomputation. Appendix~\ref{app:simulation-details} gives simulator
validation and detailed configurations.

\section{Conclusions}

By learning recurring low-interference transfer windows and carrying context
with every record, MINT makes continuous monitoring of model internals
practical in distributed LLM training.

\noindent\textbf{Limitations and scope.}
MINT assumes a repeating schedule; irregular schedules leave fewer reusable
windows. It also assumes D2H and NIC traffic share a PCIe leaf, unlike NVLink-C2C
platforms. Finally, we evaluate only Megatron-LM and a selected set of quality
signals.

\FloatBarrier
\bibliographystyle{preprint}
\bibliography{references}
\clearpage
\appendix
\section{Monitoring Interface Reference}
\label{app:monitoring-interface}
Table~\ref{tab:signal-interface-support} lists the supported events,
observation families, and user-function interfaces.

\begin{table}[!htbp]
  \centering
  \caption{Supported monitoring events, observation families, and
  user-function interfaces.}
  \label{tab:signal-interface-support}
  \small
  \setlength{\tabcolsep}{3pt}
  \renewcommand{\arraystretch}{1.1}
  \begin{tabular}{@{}p{0.23\columnwidth}p{0.72\columnwidth}@{}}
    \toprule
    Category & Interface \\
    \midrule
    Triggers & Iteration completion \\
    & Every $k$ training iterations \\
    & Validation / phase completion \\
    & Dependency invocation \\
    \midrule
    Observations & Hidden states and final residuals \\
    & Routing signals \\
    & Expert outputs and alignment \\
    & Projection weights \\
    & Model outputs and training statistics \\
    \midrule
    User functions & Python numerical transforms \\
    & Multiple outputs and dependencies \\
    \bottomrule
  \end{tabular}
\end{table}

\FloatBarrier

\section{Stored Record Reference}
\label{app:stored-records}
Table~\ref{tab:stored-record-categories} lists record categories,
representative fields, and their roles in analysis.

\begin{table}[!htbp]
  \centering
  \caption{Stored record categories and their roles in analysis.}
  \label{tab:stored-record-categories}
  \scriptsize
  \setlength{\tabcolsep}{2pt}
  \renewcommand{\arraystretch}{1.12}
  \begin{tabular}{@{}p{0.20\columnwidth}p{0.43\columnwidth}p{0.31\columnwidth}@{}}
    \toprule
    \raggedright Stored records & \raggedright Representative fields & \raggedright Purpose \tabularnewline
    \midrule
    \raggedright Observations & \raggedright \texttt{sample\_index}, \texttt{attempt\_id}, \texttt{invocation\_id}, \texttt{shard\_rank} & \raggedright Identify samples, iteration attempts, repeated invocations, and tensor shards \tabularnewline
    \raggedright Completion metadata & \raggedright \texttt{producer\_rank}, \texttt{attempt\_id}, \texttt{status}, \texttt{expected\_tensor\_count} & \raggedright Select accepted attempts and check record completeness \tabularnewline
    \raggedright Topology metadata & \raggedright \texttt{tp\_rank}, \texttt{pp\_rank}, \texttt{weight\_layout\_json}, \texttt{manifest\_json} & \raggedright Describe tensor layouts, parallel groups, and expert placement for reconstruction \tabularnewline
    \raggedright Analysis results & \raggedright User-declared columns & \raggedright Store derived metrics and tensor outputs \tabularnewline
    \bottomrule
  \end{tabular}
\end{table}

\FloatBarrier

\section{Reconstruction Helper Reference}
\label{app:reconstruction-helpers}
Table~\ref{tab:reconstruction-helpers} lists the built-in reconstruction
helpers and their input and output layouts.

\begin{table}[!htbp]
  \centering
  \caption{Built-in reconstruction helpers.}
  \label{tab:reconstruction-helpers}
  \scriptsize
  \setlength{\tabcolsep}{3pt}
  \renewcommand{\arraystretch}{1.0}
  \begin{tabular}{@{}p{0.47\columnwidth}p{0.49\columnwidth}@{}}
    \toprule
    Helper & Input $\rightarrow$ output \\
    \midrule
    \texttt{merge\_token\_shards} & Hidden/router token slices $\rightarrow$ token $\times$ feature. \\
    \texttt{merge\_vocab\_shards} & Vocabulary shards $\rightarrow$ token $\times$ vocabulary. \\
    \texttt{merge\_vocab\_topk} & Local top-$k$ values + indices $\rightarrow$ global top-$k$ values + vocabulary IDs. \\
    \texttt{merge\_routing\_shards} & Selected expert IDs/routing weights $\rightarrow$ unpadded token $\times$ top-$k$. \\
    \texttt{merge\_weight\_shards} & Q/K/router weight shards $\rightarrow$ full projection matrix. \\
    \texttt{merge\_token\_means} & Shard means $\rightarrow$ mean weighted by valid-token counts. \\
    \texttt{sum\_token\_counts} & Disjoint token-slice counts $\rightarrow$ sum. \\
    \texttt{reconstruct\_expert\_outputs} & Packed expert outputs + routing metadata $\rightarrow$ token $\times$ top-$k$ $\times$ hidden; expert IDs. \\
    \bottomrule
  \end{tabular}
\end{table}

\FloatBarrier

\section{Unmonitored Baselines}
\label{app:unmonitored-baselines}
\begin{table}[!htbp]
  \centering
  \caption{Unmonitored throughput and mean iteration time by model and
  training or validation phase.}
  \label{tab:control-throughput}
  \scriptsize
  \begin{tabular}{@{}llrr@{}}
\toprule
Model & Workload group & Seconds & Tokens/s \\
\midrule
Qwen3-30B & Training & 13.045 & 20,095 \\
Qwen3-Next & Training & 33.520 & 7,820 \\
OLMoE & Training & 3.438 & 76,255 \\
Qwen3-30B & Validation & 4.130 & 63,468 \\
Qwen3-Next & Validation & 11.211 & 23,383 \\
OLMoE & Validation & 1.554 & 168,684 \\
\bottomrule
\end{tabular}

\end{table}

\FloatBarrier

\section{Amortized Validation Cost}
\label{app:amortized-validation-cost}
Validation monitoring adds cost only during periodic validation. For $N$
training iterations and $M$ validation iterations, let $T$ and $V$ be their
unmonitored mean durations and $V_m$ the monitored validation duration.
The additional validation-capture time as a percentage of the unmonitored
training-plus-validation cycle is
\begin{equation*}
  \frac{M(V_m-V)}{NT+MV}\times 100\%.
\end{equation*}

For the cadences in Section~\ref{sec:overhead}, $M=32$ for all three models;
$N=500$ for Qwen3-30B and Qwen3-Next, and $N=2{,}000$ for OLMoE.
Substituting these cadences and the measured mean durations for
unmonitored training, unmonitored validation, and MINT validation-quality
capture into the formula gives amortized monitoring costs of
\ResultValue{qwen_quality_amortized}\% for Qwen3-30B,
\ResultValue{next_quality_amortized}\% for Qwen3-Next, and
\ResultValue{olmoe_quality_amortized}\% for OLMoE.

\FloatBarrier

\section{Full-Capture Stress Test}
\label{app:full-capture-stress}
\begin{figure}[!tb]
  \centering
  \includegraphics[width=\columnwidth]{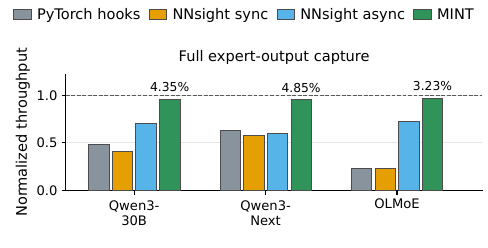}
  \caption{Capture overhead for weighted expert outputs and dispatch inverse
  maps for all source tokens, with 12~GiB GPU and pinned host buffers.
  Normalized throughput is the ratio of monitored to unmonitored throughput;
  higher is better. The unmonitored training baselines are the same as in
  Figure~\ref{fig:e2e-overhead}. MINT overhead labels are relative to these
  training baselines.}
  \label{fig:full-expert-overhead}
\end{figure}

Figure~\ref{fig:full-expert-overhead} plots the full-capture stress test
reported in Section~\ref{sec:overhead}.

\FloatBarrier

\section{Validation-Group Selection for Quality Monitoring}
\label{app:quality-selection}

\textbf{Data and grouping.}
We use all validation documents from OLMoE's S2ORC, Pile, and Dolma Reddit
sources~\cite{muennighoff2025olmoe}, covering scientific text, heterogeneous
document types, and discussion posts. We pool 14 S2ORC domain streams into
five topic groups and 15 Pile components into nine groups; Reddit forms
one group. The resulting 15 groups span biology, mathematics/computing,
language/humanities, physical science/technology, and mixed academic text.
Inputs and token samples are fixed across checkpoints.
Table~\ref{tab:quality-pooling} lists our pooling groups.

\begin{table}[!ht]
  \centering
  \scriptsize
  \caption{Validation streams used in our experiments and their pooling
  into 15 groups.}
  \label{tab:quality-pooling}
  \setlength{\tabcolsep}{3pt}
  \renewcommand{\arraystretch}{1.0}
  \begin{tabular}{@{}lp{0.29\columnwidth}p{0.53\columnwidth}@{}}
    \toprule
    Source & Pooled group & Constituent domains \\
    \midrule
    S2ORC & Physical science \& engineering & Astrophysics, Condensed Matter, Electrical Engineering \& Systems Science, Nonlinear Sciences, Physics \\
    S2ORC & Mathematics \& computing & Computer Science, Mathematics, Statistics \\
    S2ORC & Society, humanities \& finance & Art, Philosophy, Economics, Quantitative Finance \\
    S2ORC & Biology & Quantitative Biology \\
    S2ORC & Unresolved label & Ambiguous or unmatched top-level label recovery \\
    \midrule
    Pile & Mathematics \& code & DM Mathematics, GitHub \\
    Pile & Biomedicine & NIH ExPorter, PubMed Abstracts, PubMed Central \\
    Pile & General web \& reference & OpenWebText2, Pile-CC, Wikipedia (English) \\
    Pile & Film \& TV dialogue & OpenSubtitles \\
    Pile & Discussion \& QA & HackerNews, StackExchange \\
    Pile & Email correspondence & Enron Emails \\
    Pile & Law & FreeLaw \\
    Pile & Technical patents & USPTO Backgrounds \\
    Pile & Mixed academic & arXiv \\
    \midrule
    Dolma & Reddit & Reddit \\
    \bottomrule
  \end{tabular}
\end{table}

\textbf{Candidate-group filtering.}
Using seven OLMoE checkpoints (50k--600k), we retain only the two sources
with the highest fraction of domains showing positive metric--loss
correlation: S2ORC and Pile for LiD and Pathway; Pile and Reddit for PR.
Within these sources, a group
passes if its metric correlates positively with its own loss in both values
and consecutive changes, and its two disjoint sample halves give positively
correlated metric trajectories across ten FLAME-MoE-290M-1.3B
checkpoints~\cite{kang2025flamemoetransparentendtoendresearch}, even after
removing any one checkpoint. We retain every group in a topic category
with at least one passing group: 8 for LiD, 6 for PR, and 14 for Pathway.

\textbf{Task mapping.}
At FLAME's final checkpoint (iteration 5473), task similarity uses hidden-state
variance profiles for LiD/PR and mean router probabilities from the last
four MoE layers for Pathway. For each downstream task, we rank all 15
validation groups by task--group similarity. The most similar group's loss
defines $L_1$; the mean loss of the three most similar groups defines $L_3$.
All monitors apply the same four filters over the seven prefix checkpoints:
(i) top 75\% similarity;
(ii) positive, upper-half bidirectional matching rank;
(iii) top 75\% direction-aligned residual correlation with $L_1$;
(iv) top five absolute correlations of consecutive changes with $L_3$.

Filter (ii) ranks similarity against both other groups and other tasks.
Its score is the smaller of these two ranks, each scaled from 0 (lowest)
to 1 (highest); we keep scores above zero and at least the candidate median.
For filter (iii), we flip metrics negatively correlated with their own
group's loss. We remove the linear effect of average validation loss
(the unweighted mean across all 15 groups) from both the metric and $L_1$,
then correlate their remaining variations. All filters retain cutoff
ties. Among groups passing all four filters, we choose the metric with
the largest absolute correlation with $L_1$. These assignments remain
fixed for the seven 600k--1.2M checkpoints
(Table~\ref{tab:quality-selected-domains}).

\begin{table}[!ht]
  \centering
  \small
  \caption{Validation groups used for each task and monitor.}
  \label{tab:quality-selected-domains}
  \setlength{\tabcolsep}{3pt}
  \begin{tabular}{@{}llll@{}}
    \toprule
    Task & LiD & PR & Pathway \\
    \midrule
    ARC-E & \shortstack[l]{Pile\\biomedicine} & Reddit & \shortstack[l]{S2ORC\\math/computing} \\
    CommonsenseQA & \shortstack[l]{S2ORC\\biology} & Reddit & \shortstack[l]{Pile film/TV\\dialogue} \\
    HellaSwag & \shortstack[l]{Pile\\biomedicine} & Reddit & Pile law \\
    WinoGrande & \shortstack[l]{S2ORC\\biology} & Pile law & \shortstack[l]{S2ORC\\biology} \\
    \bottomrule
  \end{tabular}
\end{table}

\FloatBarrier

\section{Q/K Update-Spectrum Monitor}
\label{app:qk-update-spectrum}
The Q/K health study applies the update-spectrum
monitor~\cite{huang2026mechanismmonitors}, which is motivated by structured
numerical errors~\cite{qiu2026lowprecision}. For adjacent snapshots, it forms
\[
  \Delta_2=\Delta W_Q W_K^\top+W_Q\Delta W_K^\top,
\]
where $W_Q,W_K$ are the preceding weights. Nonzero singular values define
$p_i=\sigma_i^2/\sum_j\sigma_j^2$, entropy $H=-\sum_i p_i\log p_i$, and
per-head effective rank $e^H$; concentrated updates lower these metrics.

\FloatBarrier

\section{Expert Duplication Setup}
\label{app:expert-duplication}
Megatron-LM PR~\#8045~\cite{megatron8045} addresses checkpoint identifiers
that load one expert's weights into another slot. We reproduce the defect
with 64 ranks, EP$=32$, expert-DP$=2$, and mismatched global and
model-specific EP groups. One replica overwrites slots 32 and 33 with
experts 0 and 1; the other reverses this mapping.
A separate controlled continuation measures the first replica's pattern:
after ten identical iterations, the faulty branch duplicates two of 64
expert slots per layer; both branches then train for twenty iterations.
Global batch size is 2, microbatch size 1, and the checkpoint-aligned cosine
learning-rate schedule starts at $3.986\!\times\!10^{-4}$.

\FloatBarrier

\section{Simulated Scalability}
\label{app:simulation-details}

Our Phantora-based simulator~\cite{316690} models Megatron training and
monitoring traffic sharing communication/copy resources, using H100 profiles
and balanced MoE routing. We compare PyTorch hooks, synchronous and asynchronous NNsight, and MINT
for hidden-state monitoring, excluding persistence.
Normalized throughput is the ratio of monitored to unmonitored throughput under matched model, hardware, GPU count, and training settings.

\noindent\textbf{Simulator validation.}
At the physical 32-GPU Qwen configuration, simulation reproduces the measured ranking of monitoring methods by overhead. Both measurements and simulation show substantially lower overhead for MINT than for the other methods (Table~\ref{tab:simulation-validation}).
For PyTorch hooks and both NNsight variants, predicted monitoring overhead differs from measured overhead by 5.3--13.8\% of the measured value. For MINT, measured and predicted overheads are 0.0016\% and 0.0204\%, respectively, both below 0.1\%.
 
Separately, predicted iteration durations differ from measured durations by at most 6.01\% of the measured value, including unmonitored training and all four monitoring methods.

\begin{table}[t]
  \centering
  \caption{Measured versus simulated hidden-state monitoring overhead on
  32 GPUs with Qwen3-30B. Error is the absolute difference in percentage
  points (pp).}
  \label{tab:simulation-validation}
  \scriptsize
  \begin{tabular}{@{}lrrr@{}}
    \toprule
    Method & Measured (\%) & Simulated (\%) & Error (pp) \\
    \midrule
    PyTorch hooks & 33.024 & 28.453 & 4.571 \\
    NNsight sync & 40.824 & 36.066 & 4.758 \\
    NNsight async & 37.732 & 35.714 & 2.018 \\
    MINT & 0.0016 & 0.0204 & 0.0188 \\
    \bottomrule
  \end{tabular}
\end{table}

\noindent\textbf{GPU-count scaling.}
We scale Qwen from 32 to 1,024 GPUs with TP$=8$, PP$=2$, EP$=16$,
DP$=2$--64, and expert-DP$=1$--32. Sequence length is 4,096 and microbatch
size is one; global batch scales from 64 to 2,048, keeping 32 microbatches
per DP replica. MINT and unmonitored training use partial Transformer Engine
CUDA Graphs; the other methods run eagerly.
MINT retains 99.90--99.98\% of unmonitored throughput (0.0204--0.0969\% overhead), versus
77.85--82.67\% for PyTorch-Hook, 73.49--78.03\% for NNsight sync, and
73.68--78.23\% for NNsight async (Figure~\ref{fig:scalability}a).

\noindent\textbf{Large-model case studies.}
Figure~\ref{fig:scalability}b models Llama~3 405B~\cite{grattafiori2024llama3herdmodels}
on 8,192 H100 GPUs and DeepSeek-V3~\cite{deepseekai2024deepseekv3technicalreport}
on 2,048. Both use BF16 Megatron, non-interleaved 1F1B,
a distributed optimizer, full per-layer activation recomputation, and
microbatch size one; all methods and unmonitored controls run eagerly.
Llama has 126 layers, hidden width 16,384, TP$=8$, PP$=16$, DP$=64$,
sequence length 8,192, and global batch 2,048 (32 microbatches per replica).
DeepSeek has 61 layers, hidden width 7,168, MLA, 256 routed experts with
top-8 routing, and one MTP layer; TP$=1$, PP$=16$, EP$=64$, DP$=128$,
expert-DP$=2$, sequence length 4,096, and global batch 15,360
(120 microbatches per replica).

Against unmonitored times of 20.496\,s and 168.079\,s
(corresponding to 818,552 and 374,315 tokens/s), MINT adds 0.08772\%
and 0.1154\% overhead for Llama and DeepSeek, respectively. Other methods
add 15.421--24.456\% and 12.698--22.699\%.

\FloatBarrier

\FloatBarrier
\end{document}